\documentclass{article}
\usepackage{microtype}
\usepackage{graphicx}
\usepackage{subcaption}
\usepackage{booktabs}
\usepackage{tabularx}
\usepackage[table]{xcolor}
\definecolor{focusrow}{HTML}{E5ECFC}
\newcolumntype{Y}{>{\raggedleft\arraybackslash}X}
\usepackage[hyperfootnotes=false]{hyperref}

\usepackage[preprint]{icml2027}
\usepackage{amsmath,amssymb,mathtools,amsthm}

\newcommand{\norm}[1]{\lVert#1\rVert_2}
\newcommand{\ind}{\mathbf{1}}
\newcommand{\figref}[1]{Figure~\ref{#1}}
\newcommand{\tabref}[1]{Table~\ref{#1}}

\icmltitlerunning{AeroDive: Skydive as a Zero-Shot Pilot for Aerial VLN}
\begin{document}
\twocolumn[
  \icmltitle{AeroDive: Skydive as a Zero-Shot Pilot \texorpdfstring{\\}{}for Aerial Vision-Language Navigation}
  \vspace{-0.18in}
  \begin{icmlauthorlist}
    {\fontsize{10.95}{13}\selectfont
    \makebox[0.205\linewidth][c]{\icmlauthor{Jiabin Lou}{zju}}%
    \makebox[0.205\linewidth][c]{\icmlauthor{Chenxi Sang}{zju}}%
    \makebox[0.205\linewidth][c]{\icmlauthor{Haobo Zhou}{zju}}%
    \makebox[0.205\linewidth][c]{\icmlauthor{Yifan Chen}{zju}}\par
    \makebox[0.205\linewidth][c]{\icmlauthor{Yirong Yang}{buaa}}%
    \makebox[0.205\linewidth][c]{\icmlauthor{Haopeng Wang}{buaa}}%
    \makebox[0.205\linewidth][c]{\icmlauthor{Xinyu Liu}{buaa}}%
    \makebox[0.205\linewidth][c]{\icmlauthor{Wenjun Wu}{buaa}}\par
    }%
    \vspace{2pt}
    {\normalsize
      \textsuperscript{1}\,Zhejiang University, Hangzhou, China\qquad
      \textsuperscript{2}\,Beihang University, Beijing, China\par}
  \end{icmlauthorlist}
  \icmlkeywords{Aerial navigation, Skydive, zero-shot navigation, multi-view perception, inference latency, feedback control}
  \vskip 0.085in
]
% Both affiliations appear under the authors. Keep the contact email in the first-column footnote.
\makeatletter
\global\icml@noticeprintedtrue
{\let\thefootnote\relax
 \footnotetext{\hspace*{-\footnotesep}Jiabin Lou \textless{}\href{mailto:loujiabin@buaa.edu.cn}{\textsf{loujiabin@buaa.edu.cn}}\textgreater{}\\
   \Notice@String}}
\makeatother

\begin{abstract}
In aerial vision-language navigation, a landmark that distinguishes a target may leave the camera's field of view before the target's finer details become visible. We present AeroDive, a zero-shot framework that enables Skydive to pilot a simulated drone as a robot-use agent. Given a language instruction, Skydive combines five synchronized views with motion feedback to plan short paths, select a site for depth-guided descent and decide whether to stop after a closer look. For continuous flight, we derive a speed bound from the earliest position at which the pilot can combine the required views and the distance needed for inference and braking. We relate the choice of descent site to the final hover position and analyze 1,750 decisions to distinguish tracking errors from missed approaches and incorrect stops. On the evaluated tasks in TravelUAV's unseen-object (UO) split, AeroDive achieves 57.89\% success and 50.21\% success weighted by path length~(SPL).
Code is available at~\mbox{\small \href{https://github.com/Admire-ljb/AeroDive}{\textsf{https://github.com/Admire-ljb/AeroDive}}}.
\end{abstract}

\begin{figure*}[t]
\centering
\includegraphics[width=\linewidth]{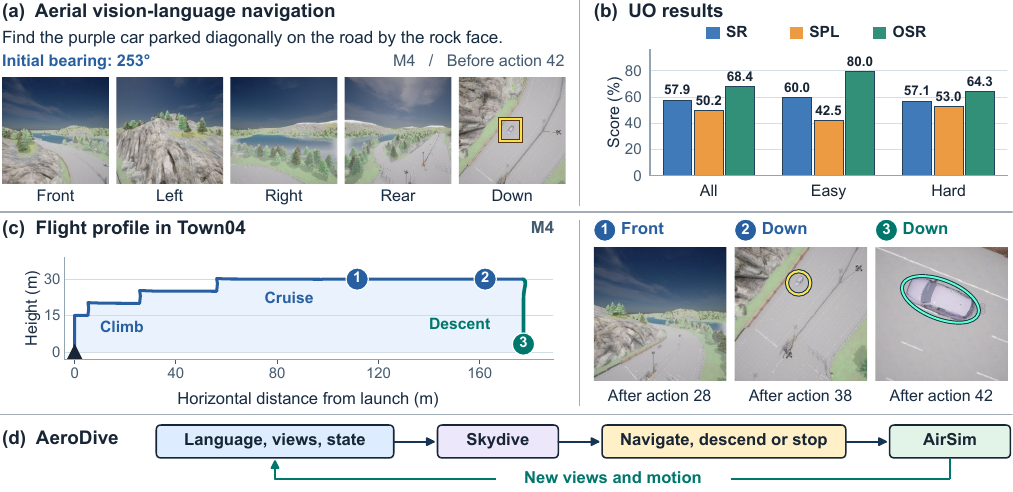}
\caption{\textbf{AeroDive in flight.} (a) Five simultaneous views and a shortened instruction from flight M4. (b) UO scores by reference length, using planned OSR. (c) Measured height relative to launch. Numbered points link the profile to frames after actions 28, 38 and 42. Skydive stops at action 43. (d) The policy receives updated observations after each maneuver. Outlines mark the car for the reader.}
\label{fig:pilot}
\end{figure*}
\section{Introduction}
\label{sec:intro}
A robot-use agent (RUA) operates a robot through an interface that returns observations and accepts commands~\citep{isola2026rua}. A drone can fly past a target while its pilot decides how to approach it. Overlapping inference with execution reduces delay~\citep{specrua}, and slowing down in complex scenes gives the pilot more time to plan~\citep{thunderbird}. Even on a fixed route, the time available to decide depends on the instruction.

Consider the car in \figref{fig:pilot}. Finding a purple car may take a single downward view. Finding the one parked diagonally beside a rock face also requires spatial context. A pilot that matches the car across cameras can recall the landmark from the forward view and check the parking angle from above.

\textbf{AeroDive} lets Skydive, a computer-use agent~\citep{skydive}, serve as the drone's RUA. PyRUA~\citep{pyrua} streams five views from TravelUAV~\citep{travel}. Skydive proposes a seven-point path or selects a site for descent. A local controller executes the maneuver. After a verified hover, Skydive decides whether to stop or resume the search.

We ask whether the pilot can gather the required views and still have time to decide and brake on the same pass. We make three contributions.
\begin{list}{\textbullet}{\setlength{\leftmargin}{1.2em}\setlength{\labelsep}{.48em}\setlength{\topsep}{3pt}\setlength{\itemsep}{3pt}\setlength{\parsep}{0pt}\setlength{\partopsep}{0pt}}
\item \textbf{Zero-shot flight.} We evaluate Skydive in synchronized flight and derive how the descent site constrains the final hover.
\item \textbf{Flight analysis.} We trace 1,750 decisions to distinguish tracking errors from missed approaches and incorrect stops.
\item \textbf{Continuous flight.} We derive a speed bound and quantify the time a pilot can gain by retaining earlier views.
\end{list}

\section{Related Work}
\paragraph{From routes to objects.}
Route instructions can supply a sequence of landmarks~\citep{aerialvln}, while goal images leave the pilot to discover the route~\citep{lou2026voln}. In TravelUAV~\citep{travel}, the same landmark can guide both search and recognition. Following a road may lead to a row of cars. Identifying the one parked diagonally requires a view of how each car sits relative to the road. This distinction helps explain why a pilot can reach the right area and stop at the wrong object~\citep{mapvp}.

\paragraph{Control over the approach.}
Reward design~\citep{lou2026trainer} and corrections to failed flights~\citep{aerorsi} shape what a policy learns. The action interface determines when it can reconsider a choice. A policy can predict motion and landing together~\citep{aerovla} or select a skill spanning several control steps~\citep{options,saycan}. Skills let a language model plan maneuvers~\citep{lou2025talker,aeropilot} while a controller adjusts motion from visual feedback~\citep{servo}. In AeroDive, Skydive can descend to inspect a candidate before deciding whether to stop.

\paragraph{Recognizing the target.}
Semantic maps and local geometry help locate candidates~\citep{vlfm,simple}, yet a nearby object may be hard to see~\citep{objectnav}. ViewFly seeks a viewpoint that reveals the requested spatial relation~\citep{viewfly}. An alternative is to retrieve earlier observations when verifying a stop, as in STEMFly~\citep{stemfly}. For a passing drone, reusing an earlier view can save a return flight if the pilot can match the same object across cameras.

\paragraph{Timing a decision.}
A controller can reserve a fixed interval for planning~\citep{lou2026aeris} or discard the part of a trajectory already flown during inference~\citep{aerodash}. How much delay is tolerable depends on the target. We relate the first position where the pilot has the required views to the time remaining before it must brake.

\begin{figure*}[t]
\centering
\includegraphics[width=\linewidth]{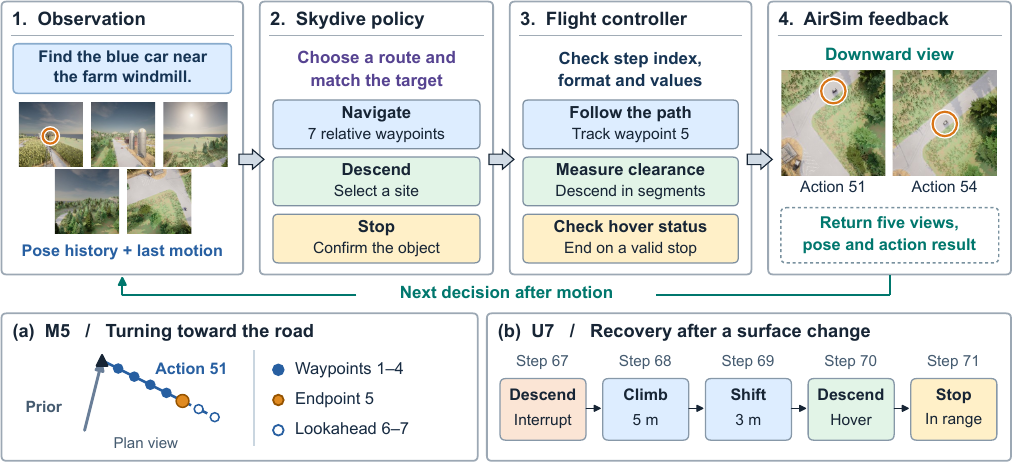}
\caption{\textbf{From an instruction to a flight command.} Skydive selects an action from the views, instruction and motion history. AirSim returns the measured outcome. (a) M5 changes direction at action 51. The upper panels show the input and two later downward views. Rings mark the windmill and car. (b) On U7, Skydive repositions after an interrupted descent.}
\label{fig:arch}
\end{figure*}
\section{AeroDive}
\label{sec:method}
\subsection{Skydive as the Flight Policy}
Skydive maps the instruction $x$, five views $V_t$ and flight history $h_t$ to a path, a descent request or a stop (\figref{fig:arch}). The instruction gives the object's appearance, surroundings and initial bearing to the nearest degree. The evaluator holds the reference route, reward and object position $g$. Success requires an explicit stop within $R=20$\,m of $g$. We use no TravelUAV parameter updates or flight demonstrations.

\paragraph{Synchronized flight.}
All reported flights use this protocol. PyRUA streams front, left and right RGB views above rear and downward views over WebRTC at 15\,Hz. AirSim pauses during inference and resumes for execution. Skydive receives a new request once the preceding maneuver ends. Each decision sees the updated views, flight stage, position history, relative attitude, previous direction and execution feedback.

\paragraph{Paths.}
A motion reply gives a decision index, stop flag, stage, direction, distance and seven offsets $u_{t,i}$. The adapter checks the index, dimensions and values. For current position $p_t$ and launch yaw $\psi_0$, the commanded points are
\begin{equation}
 p^{\mathrm{cmd}}_{t,i}=p_t+R_z(\psi_0)u_{t,i},\quad i=1,\ldots,7.
 \label{eq:path}
\end{equation}
Point five sets the endpoint and the last two guide tracking. The axes stay fixed through turns. In M4 the instruction gives a bearing of $253^\circ$. Skydive's offset at action 41 is $(-1.46,-4.78,0)$\,m, a 5\,m move along this bearing. In M5, Skydive changes the fifth offset from $(4.85,1.215,0)$ to $(-2.25,4.465,0)$\,m at action 51. The car moves toward the center of the downward view (\figref{fig:arch}a).

\subsection{When to Look and When to Act}
\label{sec:timing}
We now consider the continuous-flight extension. Suppose the drone moves along a straight segment while Skydive processes its images. Let $s$ denote distance from its start. At what speed can the pilot obtain the required views and still brake in time for inspection?

\paragraph{When to look.}
For a given candidate, let $\mathcal R$ contain the features and relations needed to distinguish it from alternatives. Let $W_{rc}$ be the positions where camera $c$ can resolve $r\in\mathcal R$, and $W_r=\bigcup_c W_{rc}$. A single synchronized frame requires $s\in\bigcap_r W_r$. With retained views of the same instance, the earliest position at which all required views are available is
\begin{equation}
 s_{\rm ready}=\max_{r\in\mathcal R}\min W_r .
 \label{eq:ready}
\end{equation}
We use sampled positions and set $\min\varnothing=\infty$. For the car in \figref{fig:pilot}, the pilot could retain the road and rock face from an earlier view and check the car's angle from above. If two similar cars cannot be reliably associated across views, the pilot needs another observation.

\paragraph{When to act.}
Let $D$ be the last position along this path that permits inspection at rest, estimated from onboard views and the authorized path. For speed $v>0$, a delay $\ell$ from request to brake onset, constant braking deceleration $\alpha>0$ and distance margin $m$, the latest request position is
\begin{equation}
 s_{\rm last}=D-m-v\ell-v^2/(2\alpha).
 \label{eq:last}
\end{equation}
The interval for a timely request is nonempty if $s_{\rm ready}\le s_{\rm last}$. Solving for speed gives, for $D>m+s_{\rm ready}$,
\begin{equation}
 v\le\sqrt{\alpha^2\ell^2+2\alpha(D-m-s_{\rm ready})}-\alpha\ell .
 \label{eq:speed}
\end{equation}
A more specific instruction can require a later view on the same route and thus lower the admissible speed. The proposed scheduler saves each view as it becomes available and requests a decision at $s_{\rm ready}$. If the pilot would reach $s_{\rm last}$ first, the controller reduces speed in advance. Appendix~\ref{sec:schedule} describes estimation and handling of late replies. Skydive judges identity from the associated images.

\subsection{Approach and Stopping}
\paragraph{Flight control.}
Skydive chooses the route and changes in altitude. The controller checks clearance, holds altitude on level paths when requested and can brake or recover from tilt. Skydive checks a candidate's orientation, surface and nearby landmarks. When it requests descent at $(x_a,y_a)$, the controller estimates vertical clearance $H$ from depth and camera tilt (Appendix~\ref{sec:implementation}).

\paragraph{Descent.}
With world coordinate $Z$ increasing downward and $H>4.9$\,m, the controller divides the drop to a nominal 4\,m hover into equal segments of at most 5\,m,
\begin{align}
 \delta &= (H-4)/\lceil(H-4)/5\rceil, \label{eq:drop}\\
 w_i &= (x_a,y_a,Z+i\delta/5),\quad i=1,\ldots,7 .
\end{align}
The controller flies to point five and recomputes the next segment from the new depth measurement. Redistributing the remaining distance avoids a very short final correction. Over a level surface a drop $\Delta Z$ gives $H'\simeq H-\Delta Z$. A discrepancy above 2.5\,m, progress below 0.2\,m, clearance below 3\,m, drift above $d=1.5$\,m or invalid depth interrupts descent. If flight continues, Skydive receives fresh views and an interruption report. In U7 it climbs and moves sideways before requesting another descent (\figref{fig:arch}b).

\paragraph{Stopping.}
At $H\le4.9$\,m or the segment limit, a verified hover requires $3\le H\le5$\,m, drift at most $d$ and speed below 0.3\,m/s. Skydive may then stop or fly on. Moving closes the stop opportunity until the next verified hover. An early stop allows one stationary reconsideration if budget remains. Two consecutive premature stops end the flight in failure.

\subsection{Approach Geometry}
For evaluation, let $\rho_t$ be the horizontal distance to $g$ and $z_t$ the height above it. After descending $\Delta$ from request $a$ to position $b$,
\begin{equation}
 D_b^2=\rho_b^2+(z_a-\Delta)^2.
 \label{eq:sphere}
\end{equation}
For final horizontal offset $r\le R$, successful drops lie in
\begin{equation}
 \begin{aligned}
 w(r)&=\sqrt{R^2-r^2},\\
 I(r)&=[z_a-w(r),z_a+w(r)]\cap[0,\infty).
 \end{aligned}
 \label{eq:interval}
\end{equation}
Set $I(r)=\varnothing$ for $r>R$. At a verified hover, the drift limit gives $r_-=\max(0,\rho_a-d)\le\rho_b\le r_+=\rho_a+d$. Since $I(r)$ shrinks as $r$ grows,
\begin{equation}
 \Delta\in I(r_+)\ \Rightarrow\ D_b\le R\
 \Rightarrow\ \Delta\in I(r_-).
 \label{eq:bound}
\end{equation}
The inner interval guarantees an in-range endpoint for every allowed drift. The outer interval gives a necessary condition. A request beyond $R+d$ horizontally cannot end in range under this drift limit.

Let $e_b=z_b-H_b$ be the elevation of the surface below the drone relative to the object. At $\rho_b\le R$, success requires
\begin{equation}
 |H_b+e_b|\le w(\rho_b).
 \label{eq:clearance}
\end{equation}
On a slope, the surface beneath the aircraft can lie well below the target. Descending to the same clearance at two nearby sites can therefore yield different outcomes.

\begin{table*}[t]
\centering
\caption{\textbf{Aerial navigation on unseen objects.} The upper block covers the full unseen-object (UO) split~\citep[Table~3]{travel}. TravelUAV uses L1 guidance. The AeroDive row covers 19 UO tasks on one map and reports planned OSR. All refers to the tasks evaluated in each row. Easy routes have reference length $\le250$\,m and Hard routes are longer~\citep{metric}.}
\label{tab:benchmark}
\small\setlength{\tabcolsep}{1.8pt}\renewcommand{\arraystretch}{1.12}
\begin{tabularx}{\linewidth}{ll*{12}{Y}}
\toprule
& & \multicolumn{3}{c}{NE (m) $\downarrow$} & \multicolumn{3}{c}{SR (\%) $\uparrow$} & \multicolumn{3}{c}{OSR (\%) $\uparrow$} & \multicolumn{3}{c}{SPL (\%) $\uparrow$}\\
\cmidrule(lr){3-5}\cmidrule(lr){6-8}\cmidrule(lr){9-11}\cmidrule(lr){12-14}
Method & Split & All & Easy & Hard & All & Easy & Hard & All & Easy & Hard & All & Easy & Hard\\
\midrule
Random & UO & 260.14 & 174.10 & 302.96 & 0.16 & 0.48 & 0.00 & 0.16 & 0.48 & 0.00 & 0.16 & 0.48 & 0.00\\
Fixed & UO & 212.84 & 151.66 & 243.29 & 3.66 & 6.70 & 2.14 & 9.54 & 13.88 & 7.38 & 2.16 & 3.72 & 1.38\\
CMA & UO & 155.79 & 102.92 & 182.09 & 9.06 & 14.83 & 6.19 & 16.06 & 22.49 & 12.86 & 8.68 & 13.90 & 6.08\\
TravelUAV (MLLM) & UO & 118.11 & 86.12 & 134.03 & 22.42 & 24.40 & 21.43 & 46.90 & 49.28 & 45.71 & 20.51 & 22.03 & 19.75\\
\midrule
\rowcolor{focusrow}
\textbf{AeroDive} (Skydive) & UO & 122.54 & 28.66 & 156.06 & 57.89 & 60.00 & 57.14 & 68.42 & 80.00 & 64.29 & 50.21 & 42.49 & 52.97\\
\bottomrule
\end{tabularx}
\end{table*}
\begin{table}[t]
\centering
\caption{\textbf{Actions selected by Skydive.} Each path counts once. A descent request can span several segments. M denotes cross-map flights and UO denotes unseen-object flights.}
\label{tab:actions}
\small\renewcommand{\arraystretch}{1.297}
\begin{tabularx}{\linewidth}{Xrrr}
\toprule
&\multicolumn{3}{c}{Decision counts}\\
\cmidrule(lr){2-4}
Action & M & UO & Total\\
\midrule
Seven-point path & 157 & 1,551 & 1,708\\
Descent request & 4 & 15 & 19\\
Rejected path & 0 & 8 & 8\\
Explicit stop & 4 & 11 & 15\\
\midrule
\rowcolor{focusrow}
\textbf{All decisions} & 165 & 1,585 & 1,750\\
\bottomrule
\end{tabularx}
\end{table}
\section{Experiments}
\subsection{Evaluation Protocol}
\paragraph{Tasks.}
We run TravelUAV~\citep{travel} in AirSim~\citep{airsim} with a budget of 200 decisions and 200 path executions per flight. Each descent segment consumes one execution. We evaluate a single policy on two disjoint sets. UO denotes the first tasks in the unseen-object evaluation queue, all from one map. M is a cross-map development set containing seen and unseen tasks. Appendix~\ref{sec:coverage} gives the sample counts and a sensitivity analysis for task reuse.

\paragraph{Metrics.}
Success rate (SR) is the fraction of flights ending with a valid stop in range~\citep{eval}. We use $D_T$ for final distance to the object and $\mathrm{NE}=\norm{p_T-b_{\rm ref}}$ for navigation error relative to the reference endpoint $b_{\rm ref}$. Planned oracle success (OSR$_p$) credits a success or any planned waypoint strictly within 20\,m of $g$, including lookahead. Sampled oracle success (OSR$_s$) uses recorded positions. For path length $L$ and reference length $L_{\rm ref}$, set $\ell=\max(L_{\rm ref}-R,0)$. The scorer computes $\mathrm{SPL}=\ind_S\,\ell/\max(\ell,L,10^{-12})$~\citep{metric}. We report rates and SPL as percentages.

\paragraph{Recorded decisions.}
We rescore each recorded path at two events, the first descent request that executes and the first verified hover. At each cut we score the current position as a stop, retaining a failure if the event is absent. SPL uses the path up to that event. To study a change in the motion itself, we replay three matched approaches in AirSim.

\paragraph{Stops after a verified hover.}
Let $B$ be the set of flights whose first verified hover is in range and $S$ the set that end in successful explicit stops. On $N$ recorded paths, the change in success rate relative to stopping at the first verified hover is
\begin{equation}
 \mathrm{SR}_{\rm policy}-\mathrm{SR}_{\rm hover}
 =\frac{|S\setminus B|-|B\setminus S|}{N}.
 \label{eq:recover}
\end{equation}
The two counts measure how often continued search recovers a success or loses an opportunity to stop in range.

\subsection{Navigation Results}
\begin{figure*}[t]
\centering
\includegraphics[width=\linewidth]{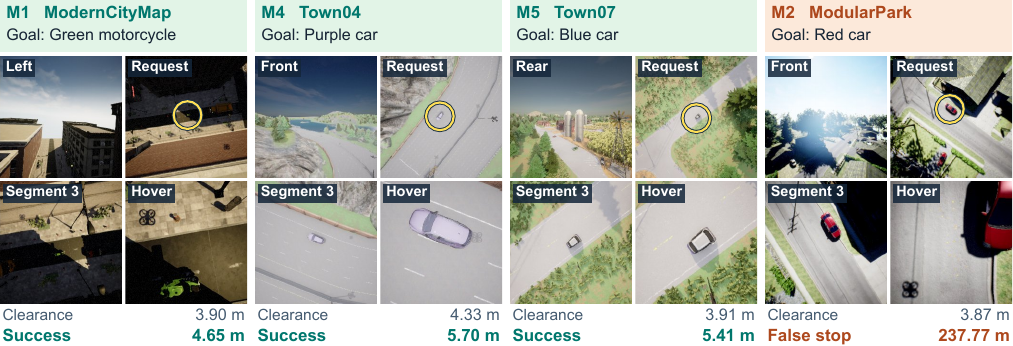}
\caption{\textbf{All four verified hovers in the cross-map set.} Each column pairs a horizontal view with downward views at the request, after three segments and at hover. Circles mark candidates. Clearance measures height above the surface. The last row gives the stop outcome and distance to the annotated object. M2 stops over a different red car.}
\label{fig:teaser}
\end{figure*}
\begin{table}[t]
\centering
\caption{\textbf{Navigation endpoint error by flight outcome.} We count actions within 1\,m of waypoint five. Medians in centimetres pool actions (Act.) or give each flight one median (Flt.).}
\label{tab:endpoint}
\small\setlength{\tabcolsep}{3.5pt}\renewcommand{\arraystretch}{1.08}
\begin{tabularx}{\linewidth}{lXrrrr}
\toprule
&&\multicolumn{2}{c}{Actions}&\multicolumn{2}{c}{Median (cm)}\\
\cmidrule(lr){3-4}\cmidrule(lr){5-6}
Set & Outcome & Total & $\le1$\,m & Act. & Flt.\\
\midrule
UO & Success & 646 & 643 & 5.67 & 5.61\\
UO & Failure & 905 & 885 & 5.72 & 5.66\\
\midrule
M & Success & 121 & 119 & 5.64 & 5.73\\
M & Failure & 36 & 35 & 6.37 & 6.44\\
\midrule
Both & Success & 767 & 762 & 5.66 & 5.67\\
Both & Failure & 941 & 920 & 5.73 & 5.86\\
\bottomrule
\end{tabularx}
\end{table}
\paragraph{TravelUAV comparison.}
TravelUAV pairs L1 guidance from the reference route with a trained trajectory decoder and Grounding DINO~\citep{travel}. It reports 22.42\% SR and 20.51\% SPL on the full unseen-object split (\tabref{tab:benchmark}). AeroDive uses the instruction, five RGB views and onboard motion history. On the evaluated UO tasks, it achieves 57.89\% SR and 50.21\% SPL. Planned and sampled OSR both reach 68.42\%.

\paragraph{Route length.}
On UO, SR is 60.00\% for Easy routes and 57.14\% for Hard routes (\figref{fig:pilot}b). Mean NE rises from 28.66 to 156.06\,m. Two Hard flights end over 500\,m from the object. Median NE rises from 3.64 to 7.31\,m (\tabref{tab:cohorts}).

\paragraph{Agent actions.}
Skydive sends a navigation path for execution in 1,708 of 1,750 decisions across M and UO (\tabref{tab:actions}). The controller applies altitude hold to 1,573 paths. It rejects seven low paths in U13 and one path with invalid clearance in U18. The remaining decisions comprise 19 descent requests and 15 explicit stops.

\paragraph{Endpoint accuracy.}
For each navigation action, we measure the 3D distance from the last recorded position to the fifth waypoint in Eq.~\eqref{eq:path}. We include interruptions and recovery. For level commands we remove the controller's altitude correction from the waypoint to recover the offset proposed by Skydive.

Across both sets (\tabref{tab:endpoint}), 1,682 of 1,708 actions (98.48\%) end within 1\,m of the proposed endpoint. The median error is 5.66\,cm for actions on successful flights and 5.73\,cm on failures. Errors above 1\,m occur on 5 of 767 and 21 of 941 actions, respectively. Giving each UO flight equal weight yields a similar pattern. The median of the per-flight medians is 5.61\,cm for successes and 5.66\,cm for failures.

\paragraph{Search near the goal.}
Six of the eight failed UO flights end without a descent request. On four of these flights, Skydive receives an observation within 5\,m horizontally above the object. We examine the 263 proposals made after the closest horizontal decision on these flights. Of these, 253 repeat the direction and distance proposed at that decision. The intermediate waypoints can vary across proposals.

\paragraph{Timing of the first descent.}
We follow each flight through its first descent request or its last decision, whichever comes first. On 15 UO flights, the aircraft is above the object and within 5\,m horizontally at a decision. In nine, Skydive requests descent immediately or at the next decision and succeeds. U16 waits 32 decisions and succeeds. U19 waits seven and fails. The other four continue the search until the flight ends.

\begin{table}[t]
\centering
\caption{\textbf{Stops along recorded paths.} We score the first occurrence of each event. Missing events count as failures. $S$ and Out count successful stops and stops beyond 20\,m. SPL uses the path up to the event.}\label{tab:stop}
\small
\setlength{\tabcolsep}{3.5pt}\renewcommand{\arraystretch}{1.1}
\begin{tabularx}{\linewidth}{Xrrrrrr}
\toprule
&\multicolumn{3}{c}{Cross-map (M)}&\multicolumn{3}{c}{UO}\\
\cmidrule(lr){2-4}\cmidrule(l){5-7}
Stop at & $S$ & Out & SPL & $S$ & Out & SPL \\
\midrule
First request &0&4&0.00&1&12&5.23\\
First verified hover&3&1&49.37&11&2&50.21\\
\rowcolor{focusrow}
\textbf{Logged decision}&3&1&49.37&11&0&50.21\\
\bottomrule
\end{tabularx}
\end{table}
\subsection{From Approach to Stop}
\paragraph{Range at the request and the hover.}
On UO, rescoring at the first request yields one success. Rescoring at the first verified hover yields 11 (\tabref{tab:stop}). The corresponding counts on M are zero and three. When a flight contains multiple requests, we pair each hover with the request that produced it.

Of 15 requests on UO, 13 lead to verified hovers. Ten approaches start outside the goal region and end inside, one starts and ends inside, and two start and end outside. On M, three approaches enter the region and one stays outside. All 14 in-range hovers satisfy the sufficient condition in Eq.~\eqref{eq:bound}. Two of the three misses, U5 and M2, begin beyond the horizontal limit $R+d$. U19 descends past the upper limit of the interval.

\paragraph{Which candidate does Skydive accept?}
On M, Skydive stops after each of the four verified hovers (\figref{fig:teaser}). The final surface clearances span 3.87 to 4.33\,m. In M1, M4 and M5, the aircraft stops within 6\,m of the target. In M2 the downward camera shows a red car at a residential building. The annotated car is 237.77\,m away. The same stop decision thus follows a close view of a different vehicle.

On UO, Skydive accepts all 11 in-range hovers and resumes search after both out-of-range hovers. It flies another 703.52\,m on U5 and 42.19\,m on U19. Both flights end in failure. Both counts in Eq.~\eqref{eq:recover} are zero in each set. Continued search removes two out-of-range stops on UO while leaving SR and SPL unchanged.

\subsection{How Far Does the Aircraft Descend?}
\begin{table}[t]
\centering
\caption{\textbf{Matched approaches.} Object distances (m) at the end of a partial descent and its replay with continuous descent. $D^\star$ changes only the vertical displacement. The last two columns give the absolute residual and its conservative bound (mm).}\label{tab:pair}
\small
\setlength{\tabcolsep}{2.2pt}\renewcommand{\arraystretch}{1.1}
\begin{tabular*}{\linewidth}{@{\extracolsep{\fill}}lrrrrr@{}}
\toprule
& \multicolumn{3}{c}{Goal distance (m)} & \multicolumn{2}{c}{Residual (mm)}\\
\cmidrule(lr){2-4}\cmidrule(l){5-6}
Target & Partial & Replay & $D^\star$ & Error & Bound\\
\midrule
Tent A &14.903 &11.334 &11.301 &33.1 &62\\
Tent B &20.655 &10.254 &10.149 &104.5 &197\\
Camo tent&13.173 &6.445 &6.445 &$<0.1$ &1\\
\bottomrule
\end{tabular*}
\end{table}
\paragraph{Matched replay.}
We use three flights from a separate replay study that ended with a stop after partial descent. For initial clearance $H_0$, that maneuver targets $\max(10,H_0/2,H_0-20)$ metres. We replay each flight up to its request and continue with depth-guided descent to hover. The paired request positions differ by at most 0.168\,m.

\begin{table*}[t]
\centering
\caption{\textbf{Goal distance at an earlier position and at hover.} We compare the selected $H\le18$\,m boundary with the hover at three scoring radii. Each group lists in-range hovers ($+$), positions moving out of range at the earlier point ($L$) and positions moving into range ($G$). For approaches ending within 20\,m, the last columns give total descent length and the portion after the earlier point.}\label{tab:threshold}
\small\setlength{\tabcolsep}{3pt}\renewcommand{\arraystretch}{1.1}
\begin{tabular*}{\linewidth}{@{\extracolsep{\fill}}lrrrrrrrrrrrr@{}}
\toprule
 & &\multicolumn{3}{c}{$R=20$\,m}&\multicolumn{3}{c}{$R=15$\,m}&\multicolumn{3}{c}{$R=10$\,m}&\multicolumn{2}{c}{Path length (m)}\\
\cmidrule(lr){3-5}\cmidrule(lr){6-8}\cmidrule(lr){9-11}\cmidrule(l){12-13}
Cohort& $n$ & $+$ & $L$ & $G$ & $+$ & $L$ & $G$ & $+$ & $L$ & $G$ & Total & Remaining \\
\midrule
Calibration&16&6&0&0&6&5&0&6&6&0&136.80&71.06\\
Cross-map (M)&4&3&0&0&3&3&0&3&3&0&66.49&39.49\\
UO&13&11&0&1&11&9&0&10&10&0&359.00&118.70\\
\bottomrule
\end{tabular*}
\end{table*}
\begin{figure}[t]
\centering
\includegraphics[width=\linewidth]{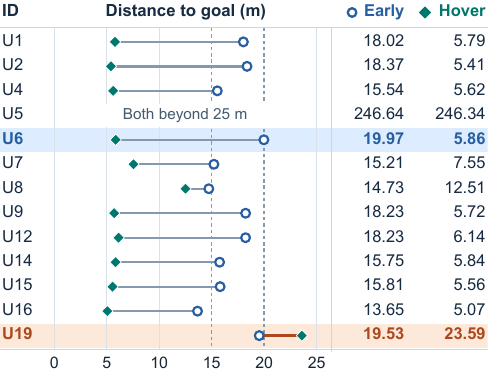}
\caption{\textbf{Goal distance at two points on each approach.} Circles mark the first boundary with $H\le18$\,m or the hover if none qualifies. Diamonds mark verified hovers. At the 20\,m radius, U19 changes from inside to outside. Both distances for U5 exceed the plotted range.}
\label{fig:radius}
\end{figure}
\paragraph{Contribution of vertical motion.}
Let $(\rho_p,z_p)$ describe the partial endpoint. Let $\Delta$ be the additional net downward displacement measured in replay. If only that displacement changed, the new distance would be
\begin{equation}
 D^\star=\sqrt{\rho_p^2+(z_p-\Delta)^2}.
\end{equation}
Let $\epsilon$ be the 3D separation of the two request positions and $\delta_p,\delta_f$ the net horizontal drifts of the partial and full maneuvers. Translating the partial endpoint down by $\Delta$ cancels the difference in vertical travel. The remaining position difference consists of the initial offset and the difference of the two horizontal displacements. Hence
\begin{equation}
 |D_{\rm replay}-D^\star|\le\epsilon+\delta_p+\delta_f.
 \label{eq:replay}
\end{equation}
We use the recorded displacements for all three terms in the bound.

\paragraph{Endpoint changes.}
Mean distance falls from 16.24 to 9.34\,m (\tabref{tab:pair}). The vertical translation predicts each replay distance to within 0.11\,m. Tent B crosses the scoring boundary. At a horizontal offset of 9.08\,m, Eq.~\eqref{eq:sphere} permits 17.82\,m of height. The partial maneuver ends at 18.55\,m, missing this limit by 0.73\,m. An additional 14.02\,m of descent brings the replay endpoint inside the sphere.

\paragraph{Feedback during descent.}
We compare each completed approach with a vertical translation computed from the initial depth reading. This calculation fixes the horizontal position and moves the aircraft down by $H_a-4$ metres for $H_a>4.9$, or zero otherwise. It gives the same in-range classification as the recorded hover on all 17 completed approaches. The 14 in-range hovers begin within 6.49\,m horizontally of the target. Even with 1.5\,m of outward drift, these sites allow over 18\,m of vertical error.

An interrupted approach illustrates why the controller checks the surface again. At the start of U7's first descent, $H_a=60.64$\,m gives a predicted final object distance of 14.06\,m. After 19.00\,m of descent the controller detects a change of surface and returns control at a goal distance of 48.91\,m. Skydive requests a 5\,m climb followed by a 3\,m lateral move. It requests descent at the new site on step 70 and stops successfully on step 71 (\figref{fig:arch}b).

\subsection{Intermediate Positions during Descent}
\paragraph{Selecting a position.}
At which point along an approach does the aircraft enter the goal region? The logged positions include the start of each segment and the verified hover after braking. We examine how often the range classification at an earlier position matches the classification at hover. We evaluate the earlier position offline, before braking and the next policy decision.

We compare 15 rules on 16 verified hovers from 30 calibration flights using the M task IDs. Each rule uses the current clearance or the number of completed segments. A rule qualifies if it preserves all 16 classifications at $R=20$\,m. Among qualifying rules we maximize the total path remaining on the six approaches that finish in range. The full selection procedure appears in Appendix~\ref{sec:paired}.

The selected rule takes the first measured clearance $H\le18$\,m, falling back to the hover. On the six in-range calibration approaches it leaves 71.06\,m of recorded flight, compared with 58.10\,m after the third segment. Raising the threshold to 20\,m changes two classifications.

\begin{figure*}[t]
\centering
\includegraphics[width=\linewidth]{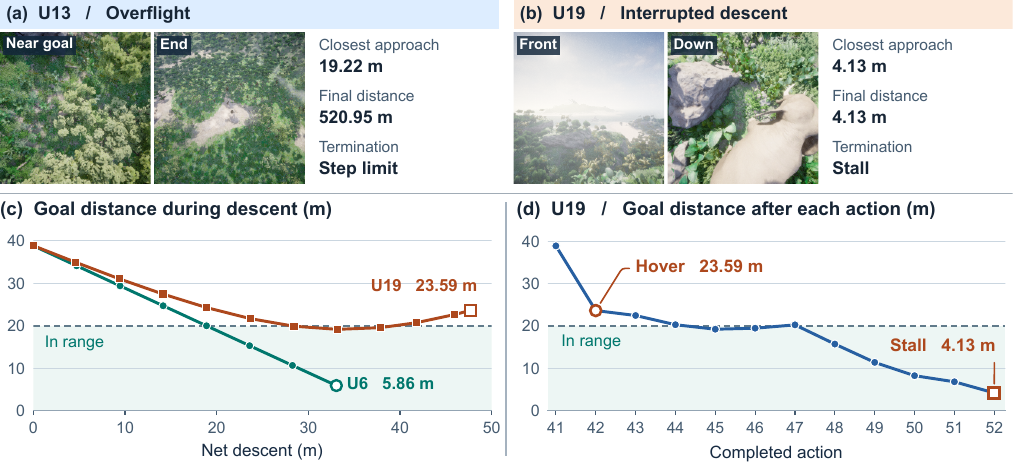}
\caption{\textbf{Two flights enter the goal region and end without a stop.} (a) U13 passes above the goal and continues flying. (b) Final views on U19. (c) Goal distance at segment boundaries during the descents on U6 and U19. Open symbols mark verified hovers. (d) On U19 the first hover follows action 42 and a second descent stalls on action 52. Shading marks distances within 20\,m.}
\label{fig:failure}
\end{figure*}
\paragraph{Sensitivity to the scoring radius.}
At the TravelUAV radius of 20\,m, the rule preserves all four classifications on M and 12 of 13 on UO (\tabref{tab:threshold}). The 11 UO approaches that end in range include 118.70\,m of travel beyond this point, one third of their 359.00\,m combined approach length. On U19 the aircraft is in range at the earlier point and outside at hover.

We also rescore the same positions at two smaller radii. At 15\,m, nine of the 11 UO approaches ending inside are outside at the earlier point. At 10\,m, all ten approaches ending inside are outside at that point (\figref{fig:radius}). The gap depends on where the earlier measurement falls along the descent. For example, at a clearance of 17.99\,m, U6 is 19.972\,m from the object, just 2.8\,cm inside the benchmark radius.

\subsection{Case Studies}
\paragraph{Flying past the target.}
U13 and U19 account for the gap between sampled oracle success and explicit success on UO. U13 comes within 19.22\,m of the object. Foliage fills much of the downward view (\figref{fig:failure}a). The aircraft continues until it reaches the action budget, ending 520.95\,m away. U19 reaches the goal region during two separate descents.

\paragraph{Two approaches from similar distances.}
U6 and the first approach on U19 begin 38.85 and 38.88\,m from their targets (\figref{fig:failure}c). Their horizontal offsets differ substantially, at 0.98 and 19.11\,m. For U19, $z_a=33.85$\,m gives a descent interval of $[27.96,39.74]$\,m at fixed horizontal position. With the most favorable drift the upper limit is 43.33\,m. The drone descends 47.67\,m, passes within 19.12\,m of the goal and finishes 13.82\,m below it.

Equation~\eqref{eq:clearance} relates the two endpoints to the underlying surfaces. The surface under U6 lies 1.95\,m above its target. Under U19 it lies 17.65\,m below the target. The respective vertical tolerances at hover are 19.98 and 5.88\,m. The larger surface offset on U19 coincides with a narrower interval of acceptable heights.

\paragraph{A second attempt on U19.}
The first descent ends at a verified hover 23.59\,m from the object after action 42. Skydive resumes search at action 43. After action 51 the drone is 6.77\,m from the target. On action 52 it completes 2.66\,m of a commanded 3.13\,m descent before stalling. The last image shows the elephant at a distance of 4.13\,m (\figref{fig:failure}b,d). The stall ends the flight before hover verification and the next stop decision.

For each observed drop, Eq.~\eqref{eq:sphere} bounds the final distance by substituting $r_-$ and $r_+$ for $\rho_b$. The smallest possible distance under the drift limit on the first descent is 22.39\,m. On the second descent, the largest is 5.15\,m. The first descent ends outside the goal region throughout this drift interval and the second ends inside.

\paragraph{Repeated commands.}
M4 succeeds with a single displacement repeated across 35 cruise actions. U10 repeats another displacement for 88 cruise actions before a collision. Both flights start with a bearing in the instruction. On M4, the repeated heading brings the car into the downward view. On U10 the drone passes 1.84\,m horizontally from the target and continues on its course.

\paragraph{Evaluation scope.}
The evaluated UO tasks cover one map and include several descriptions of the same goal locations. Each recorded action pairs RGB views with controller feedback. The evaluation covers one run per task.

\section{Conclusion}
On four UO flights, Skydive passes nearly overhead without requesting descent, even with AirSim paused during inference. On U16 it requests descent 32 decisions after its first close pass and succeeds. For continuous flight, we derive how much time a pilot can gain by matching views across cameras. How often Skydive can make that match in flight remains open.

\section*{AI Disclosure Statement}
Generative AI tools were used to refine the wording of research hypotheses proposed by the authors and to assist with translation. In addition, these tools were used for routine code revisions and \LaTeX{} formatting, and to improve the clarity of the presentation of research ideas developed by the authors.

Generative AI tools were not used to design the research methodology or experiments, implement the proposed method, conduct qualitative or thematic analysis, or interpret the experimental results. The remaining required disclosure items were not applicable to this work.

The authors verified the cited literature and supporting sources, tested AI-assisted code modifications, checked all reported results against the original experimental records, and reviewed all text processed with the assistance of generative AI.

The method presented in this work was independently developed by the authors. The authors designed and conducted the experiments, implemented the core method, and independently performed the related analyses. The authors take full responsibility for the entire submission.
%\section*{Impact Statement}
%A drone may approach the wrong target. Real flights need independent collision protection, limits on descent near people and privacy safeguards for bystanders in streamed video.

\clearpage
\appendix
\section{Scheduling Decisions in Continuous Flight}
\label{sec:schedule}
We specify the continuous-flight design for the action format in Eq.~\eqref{eq:path}. AirSim holds the observation pose during inference in the experiments of Section~4.

\paragraph{A fixed path and one candidate.}
Let $s$ measure distance along an authorized straight segment. Fix a static candidate and a nonempty set of relations. For each $r$, $W_r$ contains the sampled positions where a camera can resolve that relation. A car can remain visible long after the rock face that distinguishes it from its neighbors leaves the frame.

\begin{center}
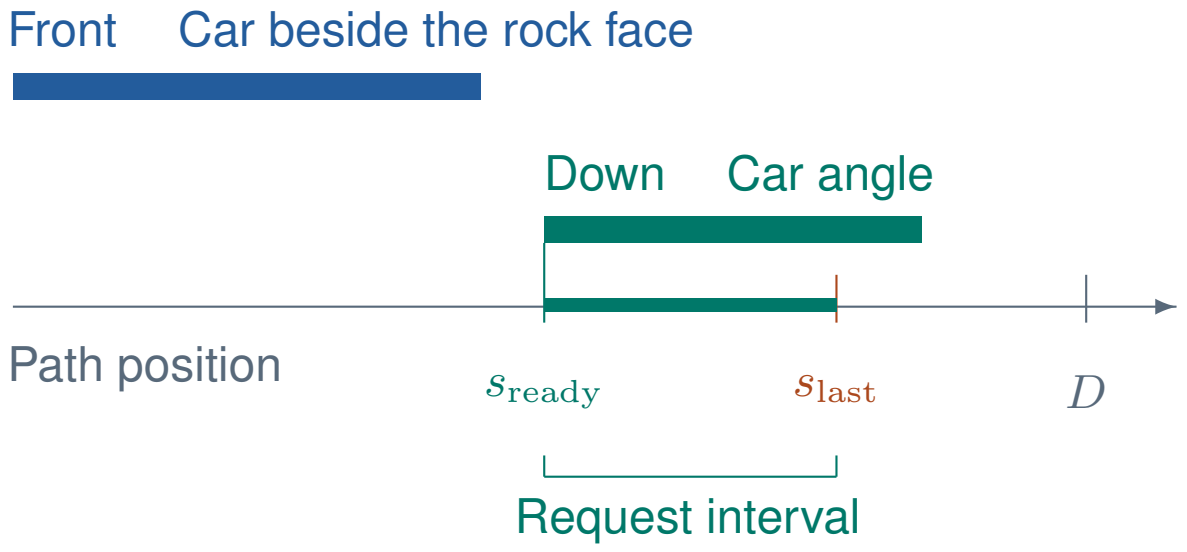

\begin{minipage}{\linewidth}
\definecolor{obsfront}{HTML}{235C9C}
\definecolor{obsdown}{HTML}{007869}
\definecolor{obscut}{HTML}{AB481D}
\definecolor{obsgray}{HTML}{58697A}
\setlength{\unitlength}{1pt}
\centering
\begin{picture}(226,105)
\small\sffamily
\put(1,94){\color{obsfront}Front \quad Car beside the rock face}
\put(2,84){\color{obsfront}\rule{88pt}{5pt}}
\put(102,67){\color{obsdown}Down \quad Car angle}
\put(102,57){\color{obsdown}\rule{71pt}{5pt}}
\put(2,45){\color{obsgray}\vector(1,0){219}}
\put(102,42){\color{obsdown}\line(0,1){15}}
\put(157,42){\color{obscut}\line(0,1){9}}
\put(204,42){\color{obsgray}\line(0,1){9}}
\put(102,44){\color{obsdown}\rule{55pt}{2.5pt}}
\put(1,31){\color{obsgray}Path position}
\put(102,32){\makebox(0,0)[t]{\color{obsdown}$s_{\rm ready}$}}
\put(157,32){\makebox(0,0)[t]{\color{obscut}$s_{\rm last}$}}
\put(204,32){\makebox(0,0)[t]{\color{obsgray}$D$}}
\put(102,13){\color{obsdown}\line(1,0){55}}
\put(102,13){\color{obsdown}\line(0,1){4}}
\put(157,13){\color{obsdown}\line(0,1){4}}
\put(129,9){\makebox(0,0)[t]{\color{obsdown}Request interval}}
\end{picture}
\captionsetup{hypcap=false}
\captionof{figure}{\textbf{Two views on one pass.} In this schematic the front view shows the scene before the downward view resolves the car's orientation. Retaining the first view permits a request between $s_{\rm ready}$ and $s_{\rm last}$. The distance from $s_{\rm last}$ to $D$ covers inference, braking and a margin.}
\label{fig:timing}
\end{minipage}
\end{center}

\paragraph{Why retaining a view helps.}
Assume retained frames refer to the same candidate. At $s$, relation $r$ has been observable exactly when $\min W_r\le s$. Maximizing over $r$ gives Eq.~\eqref{eq:ready}. A single frame requires all relations at once (\figref{fig:timing}).

\paragraph{How much time can the pilot gain?}
Let $s_{\rm joint}=\min(\bigcap_r W_r)$, with $\min\varnothing=\infty$. To brake by $D-m$, a request at $s$ allows a delay of at most
\[
 \ell_{\max}(s)=\frac{D-m-s}{v}-\frac{v}{2\alpha}.
\]
A negative value rules out even an immediate reply. For finite $s_{\rm joint}$, retaining views adds
\[
 \ell_{\max}(s_{\rm ready})-\ell_{\max}(s_{\rm joint})
   =\frac{s_{\rm joint}-s_{\rm ready}}{v}.
\]
The gain vanishes if the last relation appears while all others remain visible. For disjoint views, retained frames suffice when $s_{\rm ready}\le s_{\rm last}$.

\paragraph{Predicting useful views.}
Skydive selects distinguishing features. Each frame records the camera, pose, timestamp and candidate pixel. The interface triangulates matches across poses and projects the location into each view. If two cars fit, Skydive compares their separate histories.

Projected size, landmark visibility and occlusion predict $W_r$. A rolling buffer preserves views from before the proposal. For each relation, the interface keeps the first usable view with its capture pose until a clearer view arrives.

\paragraph{Selecting a request position.}
Onboard estimates set $D$ to the earlier of the path endpoint and the last inspection position. Flight during delay $\ell$ and braking require $s+v\ell+v^2/(2\alpha)+m\le D$, giving Eq.~\eqref{eq:last}. Solving for $v$ at $s_{\rm ready}$ yields Eq.~\eqref{eq:speed}. At $s_0$ the remaining request interval is
\[
 [\max(s_0,s_{\rm ready}),s_{\rm last}].
\]
An empty interval calls for earlier slowing or a new view. Speed changes shift the samples, so the scheduler recomputes $W_r$. For turns or acceleration, it predicts distance from the planned motion.

\paragraph{Delayed replies.}
The budget includes encoding, transport, queuing, inference and actuation. If no reply arrives by $D-m-v^2/(2\alpha)$, the controller brakes. For a late reply, the interface reconstructs the command at the capture pose, checks the current pose and discards expired motion. The identity judgment can still guide the next view.

\clearpage
\begin{table}[t]
\centering
\caption{\textbf{All eight failures in UO.} Minimum horizontal distance $\rho_{\min}$ uses decision states. Minimum 3D distance $D_{\min}$ uses all saved positions. $D_T$ is the final object distance. Distances are in metres. R/V gives all requests and verified hovers.}\label{tab:miss}
\small
\setlength{\tabcolsep}{1.7pt}
\begin{tabular*}{\linewidth}{@{\extracolsep{\fill}}lrrrrl@{}}
\toprule
ID & $\rho_{\min}$ & $D_{\min}$ & $D_T$ & R/V & End label\\
\midrule
U3 & 134.95 & 130.82 & 130.82 & 0/0 & Drift \\
U5 & 74.40 & 83.43 & 298.07 & 1/1 & Drift \\
U10 & 1.84 & 29.48 & 313.75 & 0/0 & Collision \\
U11 & 1.53 & 47.11 & 249.20 & 0/0 & Drift \\
U13 & 3.05 & 19.22 & 520.95 & 0/0 & Budget \\
U17 & 26.28 & 77.14 & 591.30 & 0/0 & Budget \\
U18 & 1.53 & 30.40 & 192.07 & 0/0 & Depth \\
U19 & 1.63 & 4.13 & 4.13 & 2/1 & Stall \\
\bottomrule
\end{tabular*}
\end{table}
\begin{table*}[t]
\centering
\caption{\textbf{Evaluation coverage by route length and task reuse.} Each task contributes one flight. Easy and Hard partition the evaluated UO tasks by reference length. We also report UO after excluding task IDs shared with a monocular study. The cross-map development set (M) contains one task per map. OSR$_p$ and OSR$_s$ use planned and sampled positions, respectively.}
\label{tab:cohorts}
\small\setlength{\tabcolsep}{3pt}\renewcommand{\arraystretch}{1.08}
\begin{tabularx}{\linewidth}{l*{9}{Y}}
\toprule
& \multicolumn{3}{c}{Flight counts} & \multicolumn{4}{c}{Navigation scores (\%) $\uparrow$} & \multicolumn{2}{c}{NE (m) $\downarrow$}\\
\cmidrule(lr){2-4}\cmidrule(lr){5-8}\cmidrule(lr){9-10}
Evaluation set & $n$ & Success & Failure & SR & OSR$_p$ & OSR$_s$ & SPL & Mean & Median\\
\midrule
\rowcolor{focusrow}
\textbf{UO} & 19 & 11 & 8 & 57.89 & 68.42 & 68.42 & 50.21 & 122.54 & 4.78\\
\quad Easy ($\le250$\,m) & 5 & 3 & 2 & 60.00 & 80.00 & 80.00 & 42.49 & 28.66 & 3.64\\
\quad Hard ($>250$\,m) & 14 & 8 & 6 & 57.14 & 64.29 & 64.29 & 52.97 & 156.06 & 7.31\\
\midrule
UO excluding reused IDs & 5 & 2 & 3 & 40.00 & 60.00 & 60.00 & 24.95 & 158.01 & 3.64\\
Cross-map (M) & 5 & 3 & 2 & 60.00 & 60.00 & 60.00 & 49.37 & 64.97 & 2.61\\
\bottomrule
\end{tabularx}
\end{table*}
\begin{table*}[t]
\centering
\begin{minipage}[t]{.482\textwidth}
\centering
\caption{\textbf{Boundary rules on the development set.} The 16 verified hovers include six in range. Loss and gain count changes to those labels. The last column sums the path remaining on the six positive approaches. Only rules with no changes qualify.}\label{tab:search}
\small
\setlength{\tabcolsep}{3.6pt}
\begin{tabularx}{\linewidth}{>{\raggedright\arraybackslash}XYYr}
\toprule
&\multicolumn{2}{c}{Label changes}&\multicolumn{1}{c}{Path (m)}\\
\cmidrule(lr){2-3}\cmidrule(lr){4-4}
Boundary&Loss&Gain&Remaining\\
\midrule
Hover&0&0&0.00\\
Request&5&0&136.80\\
\midrule
One leg&4&0&107.89\\
Two legs&4&0&80.39\\
Three legs&0&0&58.10\\
Four legs&0&0&35.32\\
Five legs&0&0&16.90\\
\midrule
$H\le6$\,m&0&0&1.58\\
$H\le8$\,m&0&0&9.32\\
$H\le10$\,m&0&0&30.62\\
$H\le12$\,m&0&0&34.81\\
$H\le14$\,m&0&0&57.96\\
$H\le16$\,m&0&0&57.96\\
\rowcolor{focusrow}
$\boldsymbol{H\le18}$\,m&0&0&\textbf{71.06}\\
$H\le20$\,m&2&0&84.47\\
\bottomrule
\end{tabularx}
\end{minipage}
\hfill
\begin{minipage}[t]{.482\textwidth}
\centering
\caption{\textbf{UO approaches.} For each flight, $\rho_a$ is the horizontal offset at the request. $D_a$, $D_c$ and $D_b$ give the goal distance at the request, the earlier boundary and the hover. $H_b$ is the final clearance. All distances are in metres.}\label{tab:paired}
\small\setlength{\tabcolsep}{1.7pt}\renewcommand{\arraystretch}{1.196}
\begin{tabular*}{\linewidth}{@{\extracolsep{\fill}}lrrrrr@{}}
\toprule
&\multicolumn{2}{c}{Request}&\multicolumn{1}{c}{Early}&\multicolumn{2}{c}{Hover}\\
\cmidrule(lr){2-3}\cmidrule(lr){4-4}\cmidrule(l){5-6}
ID & $\rho_a$ & $D_a$ & $D_c$ & $D_b$ & $H_b$\\
\midrule
U1 & 0.89 & 26.14 & 18.02 & 5.79 & 4.05 \\
U2 & 3.64 & 36.76 & 18.37 & 5.41 & 3.89 \\
U4 & 0.21 & 35.33 & 15.54 & 5.62 & 3.83 \\
U5 & 246.35 & 249.06 & 246.64 & 246.34 & 3.98 \\
U6 & 0.98 & 38.85 & 19.97 & 5.86 & 3.84 \\
U7 & 6.48 & 53.50 & 15.21 & 7.55 & 3.90 \\
U8 & 2.13 & 14.73 & 14.73 & 12.51 & 3.92 \\
U9 & 1.56 & 26.64 & 18.23 & 5.72 & 4.11 \\
U12 & 4.77 & 40.70 & 18.23 & 6.14 & 3.89 \\
U14 & 0.04 & 40.62 & 15.75 & 5.84 & 3.89 \\
U15 & 1.25 & 35.76 & 15.81 & 5.56 & 3.97 \\
U16 & 3.41 & 70.10 & 13.65 & 5.07 & 3.87 \\
U19 & 19.11 & 38.88 & 19.53 & 23.59 & 3.83 \\
\bottomrule
\end{tabular*}
\end{minipage} \space
\end{table*}
\section{Implementation Details}
\label{sec:implementation}

\paragraph{Observations and recovery.}
We discard the launch batch and check timestamps and camera extrinsics to within 0.10\,m and $1^\circ$. After BGR-to-RGB conversion, each $256^2$ image is resized to $224^2$ and then $352^2$ pixels in the $1280\times720$ stream. Level and lateral moves of at least 2\,m permit altitude correction. Hold releases at errors above 1.5\,m. Excessive tilt or speed triggers braking. Recovery ends the flight if horizontal drift exceeds 5\,m.

\paragraph{Projecting depth along gravity.}
A tilted camera's center ray can miss the surface directly beneath the aircraft. Let $r^\top=(r_x,r_y,r_z)$ be the third row of its rotation into north-east-down coordinates. The vertical ray projects to the nearest pixel to $(c,c)+f(r_y,r_z)/r_x$, with $c=127.5$ and $f=128$ pixels. For a pixel $(u_i,v_i)$ and radial depth $s_i$, we compute
\begin{equation}
 q_i=\left(1,\frac{u_i-c}{f},\frac{v_i-c}{f}\right)^\top,\quad
 h_i=s_i\,\frac{r^\top q_i}{\norm{q_i}}.
\end{equation}
A $13\times13$ window $W$ about the projection provides a near-surface estimate. To retain thin structures that cover only a few central pixels, we also inspect its inner $3\times3$ patch $C$,
\begin{equation}
 H=\min\left\{Q_{.05}\big(\{h_i\}_{i\in W_{\rm valid}}\big),\
                   \min_{i\in C}h_i\right\}.
 \label{eq:depth}
\end{equation}
A reading requires $r_x\ge0.8$ and camera-to-body separation at most 0.75\,m. At least 90\% of the window and every pixel in $C$ must have finite depth in $(0,200]$\,m. 

\paragraph{Braking and hover verification.}
Each request has a limit of 40 segments. The vertical lookahead is $\min(3,3\delta/5)$\,m. When braking is required, the controller checks for three consecutive speed measurements below 0.25\,m/s within two seconds and rechecks speed after pausing. A settled drone above 5\,m can resume descent within the request if depth remains consistent and the budget permits.

\paragraph{Stall detection.}
The descent timer resets every 0.10\,m of progress. A stall ends the flight after two seconds of simulator time without that progress. Each segment also has a five-second wall-clock limit. Across 100 segments and 8,557 polls on UO, the two longest pauses occur on U19. They last 1.821 and 2.016\,s. The second triggers the stall timer.

\begin{figure}[t]
\centering
\includegraphics[width=\linewidth]{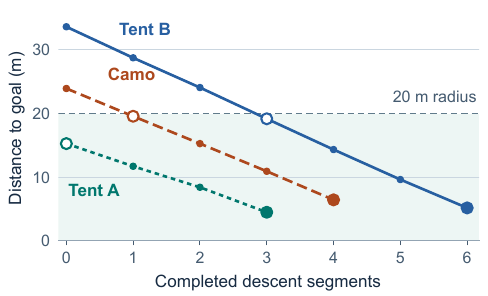}
\caption{\textbf{Distance to three tent targets.} Curves start at the descent request. Open circles mark the first recorded position within 20\,m at a segment boundary. Filled endpoints mark verified hovers.}
\label{fig:cross}
\end{figure}
\section{Failure Attribution}
\label{sec:events}
Define $E$ as visiting at least one decision state with $\rho\le R+d$. Let $A$ denote an executed descent request there and $\mathcal H$ a verified hover from such a request. Each event counts flights, irrespective of the number of requests. By the stop gate and Eq.~\eqref{eq:bound},
\begin{equation}
 S\subseteq\mathcal H\subseteq A\subseteq E .
 \label{eq:events}
\end{equation}
The UO logs contain 1,585 policy decisions and 8,290 recorded poses. Counts for $E,A,\mathcal H,S$ are 16, 12, 12 and 11. Three flights never reach a feasible horizontal region at a decision. Four reach one but never descend. One completes a hover from such a region without a successful stop (\tabref{tab:miss}).

\paragraph{Decision states and sampled positions.}
We evaluate horizontal offset at policy decisions and object distance at all recorded positions, including intermediate descent samples. In \tabref{tab:miss}, the minimum horizontal offset and minimum 3D distance can occur at different times. The terminal distance uses the last recorded pose. The termination labels describe the final event in the log.

\newpage
\section{Evaluation Coverage}
\label{sec:coverage}
\tabref{tab:cohorts} lists the task counts. The evaluated UO tasks span 16 goal locations on one map. Fourteen task IDs also appeared in a monocular study. Removing them changes SR from 57.89\% to 40.00\%. M includes seen and unseen tasks. TravelUAV reports the full 629-task unseen-object split with L1 guidance~\citep{travel}.

\paragraph{Segment timing.}
In \figref{fig:cross}, tent A starts in range. The other two approaches enter after one and three segments. All three continue for three further segments. The replay in \tabref{tab:pair} uses separate flights to these targets.

\paragraph{Reproducibility.}
The accompanying records contain per-flight scores, reference lengths, a decision ledger and the measured approach boundaries. We join scores and lengths by task ID and compute the Easy and Hard groups from the full reference lengths before the SPL adjustment. Each flight contributes once to the task scores.

\newpage
\section{Paired Measurements}
\label{sec:paired}
\paragraph{Rule selection.}
We use 16 verified hovers from 30 calibration flights on the M task IDs. \tabref{tab:search} lists the candidates in tie-breaking order. Each rule selects the request, a segment boundary or the verified hover. We use unrounded distances for all sums.

\paragraph{Sensitivity to calibration tasks.}
Thresholds up to 18\,m preserve all 16 labels. The 18\,m rule leaves the longest remaining path among eligible rules. Omitting the fourth calibration task selects 20\,m. Omitting any other task retains 18\,m.

\paragraph{Pairing.}
\tabref{tab:paired} pairs each verified hover with its own request. U7 has an earlier interruption and U19 a later stall. Both count in the flight results. U8 meets the threshold at its request. U19 moves from inside the 20\,m radius at the earlier point to outside it at hover.
\end{document}